# Generative AI for Glucose Level Prediction Using Wearable Devices

Zdenek Snajdr
*Biomed. Mobile Health Tech. Lab / Dept. of Comp. Science*
*ETH Zürich*
Zürich, CH
zsnajdr@ethz.ch

Martin Brun
*Biomed. Mobile Health Tech. Lab / Dept. of Mech. and Proc. Eng.*
*ETH Zürich*
Zürich, CH
mabrun@ethz.ch

Corin Otesteanu
*Biomed. Mobile Health Tech. Lab*
*ETH Zürich*
Zürich, CH
corin.otesteanu@hest.ethz.ch

Carlo Menon
*Biomed. Mobile Health Tech. Lab*
*ETH Zürich*
Zürich, CH
carlo.menon@hest.ethz.ch

***Abstract—* Reliable continuous glucose monitoring is crucial for diabetes management, yet current invasive techniques hinder patient adherence and quality of life. This research explores the application of generative artificial intelligence models for non-invasive blood glucose prediction using data from wearable devices, thereby reducing patients’ discomfort and complications. We benchmarked several machine learning models, including discriminative models (XGBoost) and generative models (variational autoencoders, sequence-to-sequence models), for signal-to-glucose translation, alongside time-series forecasting approaches such as autoregressive integrated moving average (ARIMA), exponential smoothing (ETS), and LSTM models for forecasting future glucose trajectories. Analyses were conducted on the BIG IDEAs Lab dataset comprising 16 participants, using leave-one-person-out cross-validation and personalized modeling strategies. In low-data personalized settings, XGBoost achieved superior accuracy (RMSE: 4.04 mg/dL), whereas generative models outperformed in the generalized leave-one-patient-out setting, achieving RMSE values down to 17.45 mg/dL. An integrated translation–forecasting pipeline combining a VAE encoder with an LSTM forecaster further attained an RMSE of 12.9 mg/dL in personalized evaluations. These findings demonstrate the promise of generative AI for clinical glucose monitoring while revealing important performance trade-offs between personalized and generalized approaches that must be addressed for real-world deployment.**

## I. Introduction

Diabetes affects 589 million adults aged 20-79 globally, rising to 853 million by 2050. It caused 3.4 million deaths in 2024 and cost over $1 trillion in healthcare. Accurate blood glucose prediction enables early intervention for dangerous fluctuations (hyperglycemia/hypoglycemia), supporting diabetes diagnosis and personalized care.

Current invasive continuous glucose monitors are accurate but cause adhesion problems, discomfort, skin irritation, and allergic reactions [1]. Non-invasive alternatives using smartwatches and AI analysis offer safer solutions. Statistical regression and machine learning models have shown good predictive performance [2]. Generative AI models like Variational Autoencoders (VAEs) and Generative Adversarial Networks (GANs) can learn meaningful representations of high-dimensional data in latent spaces. These models have proven effective in biomedical applications [3], [4] for capturing hidden patterns in time-series data.

One of the seminal studies on the classification and regression tasks on glucose data is Engineering digital biomarkers of interstitial glucose from noninvasive smartwatches [2]. While this study employs similar techniques, our work leverages generative models and a different approach to feature engineering. One of their goals was to assess whether non-invasive wearables could serve as a proxy for a continuous glucose monitor. To test this, they developed predictive models using two approaches: a population approach with LOOCV and a personalized approach. For fair comparison, we evaluate our models using the same methodology and metrics. With their regression gradient boosting decision-tree-based model using the XGBoost algorithm trained on 69 engineered features, they were able to achieve 85.67% accuracy on a leave-one-out model and 86.74% on a personalized model. This very good result for a non-invasive glucose level prediction is a strong baseline for the generative models.

One caveat of their approach is the inclusion of patients’ food logs recorded during the measurements. These contain information about the quantity, carbohydrates, sugar, protein, etc., of various foods consumed. Including such features does not correspond to a typical real-world use case where this information is usually not available. For this reason, we aim to develop reliable models that do not need this information. There are also works featuring generative AI approaches to blood glucose level prediction [5]–[7]. They rely on private datasets or datasets different from those used in [2], such as OhioT1DM or UVA/Padova, which complicates result comparison with [2]. Additionally, the papers almost exclusively report on LSTM and convolutional models, leaving other generative models such as VAEs and Sequence-to-Sequence models unexplored.

This work systematically compares machine learning models, including discriminative models (e.g., XGBoost), generative models (e.g., variational autoencoders, sequence-to-sequence models), and LSTM-based models, with statistical time-series forecasting approaches (e.g., ARIMA, ETS) to predict glucose levels using non-invasive wearable data, analyzing advantages and limitations to advance personalized healthcare solutions.

## II. Methods

### *A. Data and Preprocessing*

We used data from the public dataset BIG IDEAs Lab Glycemic Variability and Wearable Device Data [8], which includes various physiological signals, such as accelerometry (ACC), blood volume pulse (BVP), and electrodermal activity (EDA), together with blood glucose values of 16 patients with elevated blood glucose in the normal range. The data were collected over 8-10 days with the Dexcom G6 continuous glucose monitors and Empatica E4 wrist-worn wearable devices.

Dexcom glucose monitors record measurements every five minutes, while Empatica E4 data have varying sampling frequency rates, requiring standardization before analysis. Additionally, to use the measured glucose levels as ground truth, only time-aligned timeframes with both Dexcom and Empatica E4 data can be considered. By having such a constraint, we have to discard the data of patient 15 because there was no overlap of the measured values. The data features fulfilling the constraint were used together with demographic data (gender and HbA1c) to train the models. Zero-order interpolation was applied to approximate glucose values for higher sampling frequencies based on the patient ID and the timestamp.

In contrast to [2], we did not use food logs recorded by the patients. Even though the food data are essential for the correct forecasting of glucose level fluctuations, it is usually not the case to have these data provided by a smartwatch user. On the other hand, HbA1c can be measured with a simple blood test, which does not require fasting. The test provides an average blood glucose level over the past 2–3 months and is commonly used to diagnose and monitor diabetes. It is sufficient to measure the HbA1c value once, and together with other demographic data, it is reasonable to take it into consideration.

Bent et al. [2] also performed feature selection with a random forest regression model on the 69 engineered features before training the models. Our feature vector consists of 27 engineered features, and therefore, we decided not to perform any further feature selection. The complete list of features used can be found in Appendix A.

## *B. Training characteristics*

While this study employs similar techniques, our work leverages generative models and a different approach to feature engineering. For fair comparison, we evaluate our models using the same methodology and metrics. We propose a two-step approach using the BIG IDEAs Lab dataset [8] containing Empatica E4 watch signals. First, high-dimensional physiological features (accelerometry, blood volume pulse, etc.) are translated into latent representations using VAE or Sequence-to-Sequence models. Second, LSTM networks [9] predict future glucose levels from these translated data. We compare against XGBoost [10] baselines (matching [2] settings) and traditional time-series models (ARIMA [11], ETS [12]). Both personalized models and leave-one-person-out cross-validation assess generalizability.

Forecasting blood glucose levels from physiological signals acquired by wearable devices can be structured as two related tasks: (i) translating Empatica E4 sensor signals into glucose levels, and (ii) predicting future glucose values from past Dexcom measurements. To evaluate model generalizability across individuals, we employed a leave-one-person-out cross-validation (LOOCV) strategy. In addition, we trained personalized models using 50% of each participant’s longest continuous segment of data (defined as intervals with no more than 30 seconds between consecutive measurements) and evaluated them on the remaining half. The time frame of 30 seconds was chosen empirically with regard to the data variability.

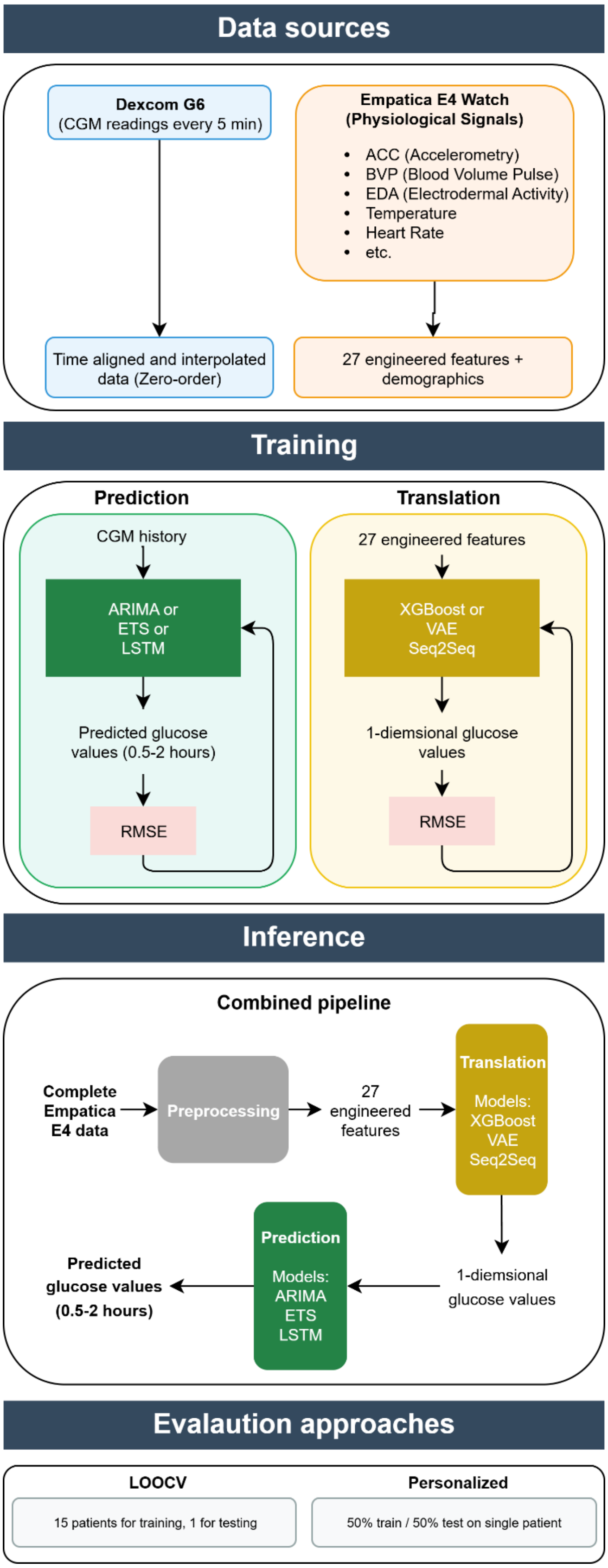

Fig. 1. Pipeline visualization

For the glucose level forecasting, we implemented a base model using ARIMA and ETS time-series forecasting models. The task was to forecast future blood glucose levels based solely on past Dexcom device measurements of blood glucose. Since ARIMA and ETS models need to be trained on one sequence consisting of concatenated glucose level data of all patients, and the "left-out" patient has to be included as well (predictions can only be made as continuations of the training input sequence), we decided not to perform leave-one-out cross-validation (LOOCV) on those models. The LSTM model, with 50 neurons in the hidden dimension and two layers, was evaluated using both metrics. These models were evaluated on predictions of 6, 12, 18, and 24 future values of five-minute intervals, corresponding to 0.5, 1, 1.5, and 2 hours, respectively. The LSTM model was trained on a set of sequences consisting of 15 past measured glucose values to predict the next glucose value. To obtain more than one prediction, for example, when we are interested in the following six values, the immediate prediction was appended to the input sequence, and this sequence was then fed to the model again, resulting in another prediction.

For the translation task, we first used an XGBoost regression model with the same hyperparameters as described in Bent et al. (2021) as the base model and then tested it against generative Sequence-to-Sequence and VAE models. The Sequence-to-Sequence model consisted of 50 hidden neurons and two layers in LSTM, and one fully connected layer with output dimension 1. The VAE encoder was a model with two layers, 18 neurons in the hidden layer, and a 1-dimensional output. The goal was to assign a blood glucose value to a vector of a patient’s data at one particular point in time. This was done in batches without shuffling to maintain the flow of the time series. As before, both LOOCV and personalized approaches were evaluated.

The final step was combining a glucose translation model with a prediction model to evaluate the resulting accuracy on future glucose predictions. We evaluated the results of the personalized VAE model combined with all predictive models. The conditions were the same as described above. LOOCV used the complete glucose data of other patients, translated Empatica data into glucose values for the left-out patient, and then predicted glucose values based on the translated values. The personalized approach used 50 percent of the longest continuous sequence of data to train both translation and prediction models, and then we evaluated the prediction on the translated data using the held-out half of the original data.

### *C. Evaluation metrics*

For results evaluation and comparison, we used the same metrics as in [2], namely Root Mean Square Error (RMSE), Mean Absolute Percentage Error (MAPE), and accuracy, defined as:

$$RMSE = \sqrt{\frac{1}{n}\sum_{i=1}^{n}(y_i - \hat{y_i})^2} \tag{1}$$

where $y_i$ represents the true values, $\hat{y_i}$ the predicted values, and $n$ the number of observations.

$$MAPE = \frac{100\%}{\mathrm{n}}\sum_{\mathrm{i}=1}^{\mathrm{n}}\left|\frac{\mathrm{y_i} - \hat{\mathrm{y_i}}}{\mathrm{y_i}}\right| \tag{2}$$

The accuracy metric is derived as the complement of MAPE:

$$\text{Accuracy} = 100\% - MAPE \tag{3}$$

However, we focus primarily on RMSE values, as they offer direct clinical interpretability by corresponding to deviations in mg/dL that can be compared against established glucose monitoring standards.

## III. Results and Discussion

TABLE I. Comparison of personalized prediction model performance across prediction horizons (6 steps = 30 min, 12 steps = 1 hour, 18 steps = 1.5 hours, 24 steps = 2 hours).

| Model | # steps | RMSE (mg/dL) | MAPE (%) | Accuracy (%) |
|---|---|---|---|---|
| **ARIMA** | 6 | **6.96** | 5.06 | 94.94 |
| | 12 | <u>11.55</u> | 8.39 | 91.61 |
| | 18 | 22.53 | 16.96 | 83.04 |
| | 24 | 16.72 | 12.05 | 87.95 |
| **ETS** | 6 | **22.57** | 18.32 | 81.68 |
| | 12 | <u>24.85</u> | 19.81 | 80.19 |
| | 18 | 25.43 | 20.09 | 79.91 |
| | 24 | 26.05 | 19.47 | 80.53 |
| **LSTM** | 6 | **9.06** | 6.33 | 93.67 |
| | 12 | 19.13 | 13.36 | 86.64 |
| | 18 | 21.94 | 13.80 | 86.20 |
| | 24 | <u>17.19</u> | 12.49 | 87.51 |

TABLE II. LSTM glucose prediction performance using leave-one-person-out cross-validation.

| Model | # steps | RMSE (mg/dL) | MAPE (%) | Accuracy (%) |
|---|---|---|---|---|
| **LSTM** | 6 | **14.25** | 10.34 | 89.66 |
| | 12 | <u>19.47</u> | 13.43 | 86.57 |
| | 18 | 26.58 | 22.25 | 77.75 |
| | 24 | 46.57 | 37.90 | 62.10 |

TABLE III. Translation model performance converting Empatica E4 physiological signals to glucose values.

| Model | Approach | RMSE ± std (mg/dL) | MAPE (%) | Accuracy (%) |
|---|---|---|---|---|
| **XGBoost** | LOOCV | 26.82 | 21.28 | 98.72 |
| | Pers. | **4.04** | 3.38 | 96.62 |
| **VAE** | LOOCV | 17.47 ± 0.0 | 14.40 | 85.60 |
| | Pers. | <u>13.75 ± 0.071</u> | 11.48 | 88.52 |
| **Seq2Seq** | LOOCV | 17.44 ± 0.0 | 14.23 | 85.77 |
| | Pers. | 105.73 ± 0.0 | 91.84 | 8.16 |

TABLE IV. Complete pipeline performance combining VAE translation with glucose prediction models.

| Model | RMSE ± std (mg/dL) | MAPE (%) | Accuracy (%) |
|---|---|---|---|
| **VAE + ARIMA** | <u>13.75</u> | 11.28 | 88.92 |
| **VAE + ETS** | 21.30 | 19.83 | 80.17 |
| **VAE + LSTM (Pers.)** | **12.90** | 10.58 | 89.42 |
| **VAE + LSTM (LOOCV)** | 24.22 | 19.57 | 80.43 |

For results evaluation and comparison, we used the same metrics as in [2], namely RMSE, MAPE, and accuracy (100-MAPE). However, we focus primarily on RMSE values as they provide more direct clinical interpretation for glucose monitoring applications. Throughout all tables, the best-performing results are indicated in bold, while the second-best results are underlined to facilitate performance comparison across models.

Tables I and II show the results of various models on the glucose level forecasting task using the longest continuous CGM data sequences. Table I compares personalized classical time-series prediction models (ARIMA and ETS) with LSTM networks for future glucose prediction across different time horizons (0.5-2 hours). LSTM models achieve the lowest

RMSE values for medium-term predictions (1-1.5 hours), while ARIMA demonstrates superior short-term performance. For 30-minute predictions, ARIMA achieves an RMSE of 6.96 mg/dL on continuous data, compared to LSTM’s 9.06 mg/dL. ETS consistently shows the highest RMSE values across all time horizons, making it unsuitable for clinical applications requiring precise glucose prediction.

Table II presents LSTM model performance using leave-one-person-out cross-validation (LOOCV) on the longest continuous CGM sequences. Personalized models consistently achieve lower RMSE values than LOOCV models. The LOOCV LSTM achieves RMSE of 14.25 mg/dL for 30-minute predictions on complete data, which represents clinically relevant performance. However, performance degrades significantly for longer horizons, reaching an RMSE of 46.57 mg/dL for 2-hour predictions.

Table III presents the performance of translation models converting Empatica E4 physiological signals to glucose values. XGBoost serves as the baseline, compared against VAE and Sequence-to-Sequence generative models. Results are averaged over ten runs for personalized models to account for training variability.

XGBoost achieves remarkably low RMSE in personalized settings (4.04 mg/dL) compared to LOOCV performance (26.82 mg/dL). This dramatic improvement demonstrates the value of patient-specific calibration for non-invasive glucose monitoring. The VAE model shows more modest performance with an RMSE of 13.75±0.071 mg/dL in personalized training and 17.47 mg/dL in LOOCV, indicating reasonable but inferior performance compared to XGBoost.

The Sequence-to-Sequence model exhibits severe convergence failures in personalized training, achieving an RMSE of 105.73 mg/dL, which is clinically unusable. This extreme degradation indicates implementation issues or fundamental architectural limitations when applied to small patient-specific datasets. XGBoost's superior personalized performance and Seq2Seq's convergence failures in low-data scenarios highlight the importance of model selection for patient-specific applications.

The achieved RMSE values have different clinical implications depending on glucose ranges. For hypoglycemic episodes (<70 mg/dL), RMSE values of 8-13 mg/dL represent 11-18% relative error, potentially affecting critical treatment decisions. In normal glucose ranges (70-140 mg/dL), the same RMSE values represent 6-11% relative error, which is clinically acceptable for routine monitoring. For hyperglycemic conditions (>180 mg/dL), RMSE of 8-13 mg/dL represents <7% relative error, providing excellent clinical utility.

Beyond statistical evaluation, these results can be contextualized in terms of clinical relevance. Performance that meets the ISO 15197:2013 accuracy standard (e.g., 95% of measurements within ±15% for values ≥100 mg/dL) is generally considered sufficient for therapeutic decision-making. The personalized VAE–LSTM pipeline, with its low RMSE of 12.9 mg/dL, demonstrates an error profile that aligns well with this practical threshold. Although the model’s errors in hypoglycemic ranges could still influence treatment timing, its overall accuracy supports use as a non-invasive screening or trend-monitoring tool rather than direct insulin dosing.

Table IV shows the performance of the complete pipeline combining personalized VAE translation with various glucose prediction models for 30-minute forecasts on the longest continuous CGM data. The VAE + LSTM combination achieves an RMSE of 12.90 mg/dL for personalized models and 24.22 mg/dL for LOOCV, demonstrating end-to-end feasibility for non-invasive glucose monitoring. VAE + ARIMA performs similarly (13.75 mg/dL RMSE), while VAE + ETS shows inferior performance (21.30 mg/dL RMSE). The VAE + LSTM combination demonstrates the best end-to-end RMSE performance, confirming the clinical feasibility of non-invasive glucose monitoring.

Our best translation performance (XGBoost: 4.04 mg/dL RMSE) approaches the precision of invasive glucose monitors, which typically achieve RMSE values of 5-8 mg/dL. The complete pipeline achieving RMSE values of 12.90-13.75 mg/dL demonstrates clinically relevant performance for non-invasive glucose monitoring applications.

Bent et al. [2] reported translation performance equivalent to approximately 15-17 mg/dL RMSE based on their reported MAPE values. Our XGBoost implementation achieves substantially better performance (4.04 mg/dL RMSE personalized), likely due to our different feature set that may capture more relevant physiological-glucose relationships, and potentially due to the fact that we report our results only on continuous data sequences. The VAE model, while showing promise in LOOCV evaluation, still underperforms compared to traditional machine learning approaches in low-data scenarios.

Data scarcity experiments confirmed that LSTM-based generative models show progressive performance degradation as training data decreases, while XGBoost maintains stable or improved performance. This finding suggests that traditional machine learning models offer superior robustness for clinical deployment, where patient-specific data may be limited initially. This analysis reveals key constraints for generative AI in glucose monitoring. Sequence-to-Sequence model failures in personalized training indicate implementation issues, hyperparameter sensitivity, or architectural limitations with small datasets. Future work should explore regularization techniques and alternative training strategies for low-data scenarios.

FDA mandates continuous glucose monitors achieve MARD< 10% with stricter accuracy in critical ranges [13]. Our models achieved an MAPE of ~10% for forecasting glucose levels up to 30 minutes from wearable devices, suggesting clinical viability. However, hypoglycemic (<70 mg/dL) and severe hyperglycemic (>300 mg/dL) ranges require higher precision, where small absolute errors create large relative errors affecting treatment decisions. Current invasive monitors achieve 8-12% MARD but suffer 20-30% user compliance issues from discomfort and skin reactions [1]. Non-invasive alternatives with 90%+ accuracy could improve adherence despite slightly reduced precision. Clinical deployment requires validation across diverse populations, physiological conditions, and extended monitoring periods.

# IV. Conclusion

This study demonstrates the clinical feasibility of non-invasive glucose monitoring, with traditional machine learning models like XGBoost achieving an RMSE of 4.04 mg/dL in low-data personalized settings for signal-to-glucose translation, and an integrated VAE-LSTM pipeline attaining an RMSE of 12.9 mg/dL in personalized evaluations. Generative models reached an RMSE of 17.45 mg/dL in generalized leave-one-patient-out settings, highlighting the potential for clinical use. From a clinical workflow perspective, such models could be integrated into smartwatch-based monitoring platforms to provide early warnings or trend visualizations for patients and clinicians. Future iterations should evaluate alarm sensitivity, latency, and interoperability with existing electronic health record systems to ensure seamless clinical adoption. These advancements represent a significant step toward improving diabetes management through enhanced patient compliance, though further validation across diverse populations is needed.

# APPENDIX

This appendix contains a list of all features used in our machine learning model.

| **Feature Name** | **Description** |
| --- | --- |
| Gender | Biological sex of the patient |
| HbA1c | Glycated hemoglobin level |
| ACC_Median | Median of accelerometer readings |
| ACC_5th | 5th percentile of accelerometer readings |
| ACC_95th | 95th percentile of accelerometer readings |
| Temp_Median | Median skin temperature |
| Temp_5th | 5th percentile of skin temperature |
| Temp_95th | 95th percentile of skin temperature |
| Temp_Mean | Mean skin temperature |
| Temp_Max | Maximum recorded skin temperature |
| Temp_Min | Minimum recorded skin temperature |
| Temp_Variability | Variability of skin temperature |
| HR_Mean | Mean heart rate |
| HR_Max | Maximum heart rate |
| HR_Min | Minimum heart rate |
| HR_Variability | Variability in heart rate |
| BVP_PPI_Mean | Mean peak-to-peak interval in BVP |
| BVP_PPI_STD | Standard deviation of BVP peak-to-peak intervals |
| BVP_Amplitude_Mean | Mean amplitude of BVP signal |
| EDA_Median | Median electrodermal activity |
| EDA_5th | 5th percentile of electrodermal activity |
| EDA_95th | 95th percentile of electrodermal activity |
| HRV_SDNN | Standard deviation of normal-to-normal intervals |
| HRV_RMSSD | Root mean square of successive differences |
| HRV_CVNN | Coefficient of variation of NN intervals |
| HRV_MeanNN | Mean of normal-to-normal intervals |
| _HRV SDSD | Standard deviation of successive differences |